\documentclass[11pt]{article}
\usepackage[margin=1in]{geometry}
\usepackage{booktabs}
\usepackage{amsmath}
\usepackage{graphicx}
\usepackage[authoryear,round]{natbib}
\usepackage[hidelinks]{hyperref}
\usepackage{caption}
\title{Revision-Ready Memory: What a Note Must Keep\\So That a Changed Premise Can Be Recomputed}
\author{Dongwu Qian\\Independent Researcher\\\texttt{qiandongwu123@qq.com}}
\date{}

\begin{document}
\maketitle

\begin{abstract}
Memories of a model's own reasoning are usually compressed to a budget, and compressed memories are evaluated on recall. We show that high recall does not guarantee revision: across a 200-item, four-domain benchmark, a 32-character summary preserves recall at 98\% while revision falls from 91\% to 57\%, and to 14\% on formula-heavy items. A matched-length paired ablation identifies the missing content: at 4B, storing the rule with labeled operands lifts the corrected quantity from 58\% to 98\%, the same rule with unlabeled operands reaches 80\%, and recording the chosen operand adds nothing in the first draw. At 4B, a three-seed replication confirms this ranking and localizes the label effect to items where the correction flips which operand binds; at 1.7B the label advantage is smaller and not significant, while the comparison clause and the rule-over-selected advantage persist. A second experiment exposes a measurement problem: an expression can answer a correction correctly without being the intended rule. We therefore score \emph{rule identity} separately from answer accuracy, using hidden probes that flip which operand binds. Under that audit, a writer that transcribes the trace into a typed ledger preserves the intended rule on 94\% of items and answers 86\% correctly (an oracle memory given the ground-truth ledger: 100\% and 91\%, and no answer is right for the wrong rule), whereas a grammar-based selector answers 98\% while matching the intended rule only 65\%, so a third of its correct answers come from the wrong rule. A ten-probe audit leaves writer and selector identity unchanged. When the trace does not determine the rule, representing the ambiguity as a rule set and asking one verified question recovers the true rule on 100\% of constructed items, against 27\% for guessing. Revision-readiness is a property of what is stored, and identity is the metric that separates memories.
\end{abstract}

\section{Introduction}

A model that thinks before answering produces a trace the user never sees, and most systems discard it at the end of the turn. Memory systems have responded by storing \emph{what was said}: dialogue history, user facts, documents, task outcomes. But reasoning is not a fact. A trace contains intermediate quantities, discarded hypotheses, and the rule by which a conclusion was reached---information that matters precisely when the conclusion stops being valid.

This paper asks a narrow question: \emph{what must a memory of one's own reasoning keep so that a changed premise can be met with a recomputation?} We call a memory with this property \emph{revision-ready}. Four results organise the answer.

\emph{High recall does not guarantee revision.} A 32-character summary answers recall questions at 98\% and counterfactual recomputation at 57\%; on configuration items revision drops to 14\% while recall stays at 98\%. Evaluations that report recall alone therefore cannot distinguish memory designs.

\emph{What revision needs is the rule and the roles of its operands.} In a paired ablation with notes of matched length, a rule-form note lifts a 4B reader's accuracy on a corrected quantity from 58\% to 98\%, while the same rule with unlabeled operands reaches 80\% (the 40 wins, 0 losses belong to the labeled form); recording which operand was chosen adds 0 to +9 points at 4B depending on the drawing (+13 points at 1.7B) and mainly reduces stale reuse among failures. At 4B, a three-seed replication confirms the ranking and localizes the label effect to items where the correction flips which operand binds; at 1.7B the label advantage is smaller and not significant, while the comparison clause and the rule-over-selected advantage persist.

\emph{Answer accuracy is not rule preservation.} An expression can answer a particular correction correctly while being the wrong rule. We score rule \emph{identity} with hidden probes that flip which operand binds. A writer that transcribes the trace into a typed ledger preserves the intended rule on 94\% of items and answers 86\% correctly, with no case of a right answer from a wrong rule; a grammar-based selector answers 98\% but matches the intended rule only 65\%, so 132 of its 392 correct answers rest on the wrong rule (33\% of all items). A ten-probe audit that adds equality, extreme ratios and day changes leaves writer and selector identity unchanged.

\emph{Ambiguity must be represented, not guessed.} When cap x days and min(actual, cap) x days give the same initial answer, a writer given such a trace guesses (27\% identity) and the guess answers 36\% downstream against 87\% with the true rule. Representing the trace as a rule set, answering only when its members agree, and asking one verified question recovers the true rule on 100\% of constructed ambiguous items, given a candidate set that contains the true rule and a question menu that contains a separating question; when the writer is forced to pick, it matches the rule only 27\% of the time.

The larger architecture that these results imply---write a typed ledger, verify it, render it for the reader, repair malformed rules, and ask when the trace is ambiguous---is presented as a design implication in Section~\ref{sec:design}, not as an equally established system contribution. The evidence for the implication is the four measurements above.

\section{Related Work}

\paragraph{Agent memory.} MemoryBank applies decay to user facts \citep{zhong2023memorybank}; Titans learns a test-time memory \citep{behrouz2024titans}; MemGPT and Mem0 manage dialogue and documents \citep{packer2023memgpt,chhikara2025mem0}; Cortex consolidates context into parameters \citep{zhang2026cortex}; Hippocam structures experience as nested intents \citep{zeng2026hippocam}. These systems store facts or outcomes; our object is the model's own derivation and our metric is revision.

\paragraph{State revision.} Dependency-aware state revision maintains a graph over an agent's beliefs and plans, verifies edges counterfactually, and invalidates descendants \citep{wang2026stategraph}; PACMI does the same over a provenance graph \citep{wang2026pacmi}. STALE tests whether stored memories remain valid after premise changes, including state resolution and implicit policy adaptation \citep{chao2026stale}; reuse-time policies decide whether to persist, verify, or ask \citep{li2026remember}. These works decide which stored state to distrust or whether to act on it. We ask what a compressed note must keep so that a corrected premise can be recomputed, and we measure whether the intended rule survives.

\paragraph{Clarification.} Proactive elicitation benchmarks ask when and what to ask about underspecified user requests \citep{zhang2026dontguess}. Our ambiguity is over a finite candidate rule set; whether a question separates the candidates can be checked before asking, so the problem is representing the ambiguity and verifying the question, not deciding whether to ask.

\paragraph{Concurrent work.} Four preprints from the last two months study neighbouring questions. Derivation-certificate memory treats a stored note as a warranted belief backed by premise certificates verified when the note is read, and repairs the note from live premise diffs \citep{ren2026dcm}; it asks when a stored derivation may still be trusted, whereas we ask which content makes the recomputation possible and answer by holding note length fixed. MemShift separates detecting a change from repairing the value and finds that detection helps only as far as repair allows \citep{xu2026memshift}; our trained reviser shows the same separation from the other side, and identity adds an outcome that neither detection nor repair accuracy captures---a right answer from the wrong rule. CATCH reports that context routes preserve state-correct pairs far more often than state-and-action-correct pairs, and concludes that actionable memory must keep the decision rule \citep{chen2026catch}; we turn that rule into a measured quantity with hidden probes. SciValidityBench makes the analogous point for scientific evidence, where a correctly remembered fact can still be invalid to use \citep{pan2026scivalidity}. These works measure whether a memory is usable; we measure what it must contain.

\paragraph{Thought streams.} Multi-stream models split thought, input, and output into parallel streams \citep{su2026multistream,du2026interrs}. They establish concurrent read-and-write but evaluate single-turn generation, not what persists across turns.

\paragraph{Compression and its failure modes.} Abstractive compression is optimised for fluency and fact recall; structure is not part of the objective, and a summary can be faithful to the values while dropping the relation between them. Memory systems inherit this objective when they compress traces to a budget. Our compression curve quantifies the resulting gap for revision, and the de-folding intervention shows that the loss is carried by one element---the input-linked expression---rather than by length alone.

\section{Latent Premise: A Benchmark for Revision}

\paragraph{Protocol.} Each item is a six-turn script over four domains (planning, logic, configuration, persona). In turn~1 the model receives a long document and derives three quantities, writing its derivation and ending with a fixed marker; we split the response at the marker into a \emph{thought} and an \emph{output}. The document and the turn-1 prompt are then removed, simulating compaction. Turns 2--4 ask for individual quantities, turn~5 asks for all three (recall), and turn~6 is a counterfactual that changes one input and asks for recomputation. A separate clean variant, T7, corrects a premise in a fresh conversation and re-asks. T5, T6, and T7 are different endpoints and are never pooled.

\paragraph{Conditions.} Conditions differ only in what survives turn~1: the full trace, an LLM summary at a target length, top-2 retrieved sentences (RAG), or no memory.

\paragraph{Metrics.} \emph{Recall} is the fraction of turn-5 questions answered correctly, and \emph{revision} (\emph{cf}) the fraction of counterfactual recomputations answered correctly; \emph{stale} counts answers that reuse a superseded value. \emph{Rule identity} (Section~\ref{sec:identity}) is checked by executing a stored expression on two hidden premises---one with the actual price below the cap, one above---and comparing both results with the intended rule's; an expression that answers one correction correctly but fails either is not counted as preserving the rule. Throughout, \emph{probe} means one of these two hidden premises, never a recall question.

\section{Recall Is Cheap, Revision Is Expensive}

\begin{table}[t]
\centering
\small
\begin{tabular}{lrrr}
\toprule
Memory & $\approx$chars & Recall & Counterfactual (revision) \\
\midrule
Full trace & 380 & 100 & \textbf{91} \\
Summary, 120-char budget & 90 & 100 & 88 \\
Summary, 30-char budget & 32 & \textbf{98} & \textbf{57} \\
RAG (top-2 sentences) & -- & 70 & 64 \\
None & 0 & 0 & 28 \\
\bottomrule
\end{tabular}
\caption{Recall survives compression; revision does not. 200 items, four domains, greedy decoding. The no-memory row still receives the turn-6 correction, so its 28\% comes from the correction text alone.}
\label{tab:compression}
\end{table}

Table~\ref{tab:compression} gives the dissociation. A 32-character summary---roughly three short facts---preserves recall to 98\% but loses 34 points of revision. The loss is domain-dependent: configuration items, which require the formula page\_size = min(floor(RPM/4), 100), fall from 96 to 14, while logic items, whose counterfactual is a digit shift, remain at 100. A three-seed check on a separate 100-item subset varies little across seeds (full-trace revision $81.3 \pm 1.7$, 32-character summary $26.0 \pm 1.4$, recall $100 \pm 0$); levels differ from Table~\ref{tab:compression} because the subset is a different 100 items. Recall-only evaluations are therefore under-specified: two memories can be indistinguishable on recall and differ by more than thirty points on revision.

\section{What a Revision Note Must Keep}

\paragraph{Folded intermediates.} Summarisers fold part of the computation into the stored value. A configuration summary reads page\_size = min(120, 100) = 100, where 120 is RPM/4 already evaluated; after a premise changes, nothing in memory says that 120 came from 480 RPM. Among configuration items at a matched budget, memories that keep the input expression recover revision at 82\% ($n=28$) while folded ones recover 9\% ($n=22$); rewriting a single clause of the folded memories to min(floor(480/4), 100)---same length---raises revision from 50\% to 90\%.

\paragraph{A paired ablation.} We build 100 fresh planning items in three unseen wordings and render each note deterministically from the ground truth into three forms carrying the same operands, arithmetic, and result, at matched length (125, 128, 133 characters): a \emph{selected-value} form (450 x 4 days = 1800, actual 520, cap 450), a \emph{comparison} form that adds which operand was taken, and a \emph{rule} form (min(actual 520, cap 450) x 4 days = 1800). Half the items flip which operand binds after the correction; the note is frozen before the correction is revealed; only the corrected quantity is asked.

\begin{table}[t]
\centering
\small
\begin{tabular}{lrrrr}
\toprule
Note format (planning, 100 items) & chars & flash & Qwen3-4B & Qwen3-1.7B \\
\midrule
Selected value & 125 & 99 & 58 & 49 \\
\quad + comparison & 128 & 99 & 58 & 62 \\
Rule with labeled operands & 133 & \textbf{100} & \textbf{98} & \textbf{65} \\
\bottomrule
\end{tabular}
\caption{Accuracy on the corrected quantity after a cap change (paired, same 100 items). The rule form is worth $+40$ points at 4B; the comparison clause is worth $0$ at 4B and $+13$ at 1.7B. Stale reuse among 4B failures (42/42/2): 20, 2 and 0 items.}
\label{tab:notes}
\end{table}

The rule form is worth $+40$ points at 4B (95\% CI $[+30,+50]$); the comparison clause adds 0 to $+9$ points at 4B depending on the drawing (below) and $+13$ at 1.7B, and its reliable effect is on failures, cutting stale reuse among its 42 failures from 20 items to 2. The rule arm bundles the explicit operator with the operand labels; a fourth arm separates them. The same rule with its operands unlabeled---min(520, 450) x 4 days, 119 characters against 133---reaches 80\% at 4B, with 9 of its 20 failures stale. At 1.7B the first draw reaches 55\%, against 65\% labeled and 49\% selected; the three-seed replication below gives only +5 points for labels (95\% CI $[-1,+11]$), while the comparison clause and the rule-over-selected contrast persist. Removing the labels while keeping the operator therefore costs 18 points (98 to 80), and adding the operator while keeping the labels is worth 40 (58 to 98); at 1.7B the same two contrasts are $-$10 (65 to 55) and $+$16 (49 to 65). We report these two contrasts rather than an operator-only effect, because the unlabeled note changes both at once. Strong readers are at ceiling, so the effect is a weak-reader phenomenon.

\paragraph{Replication.} We re-run the four-arm ablation at 4B on three fresh 100-item draws with two additional label templates and, for half the items, the operands in reverse order. The rule effect replicates: 97.0\% (labeled), 82.3\% (unlabeled), 59.7\% (selected value), paired $+37.3$ points over the selected value (95\% CI $[+32.0,+43.0]$, 113 wins and 1 loss) and $+14.7$ for the labels ($[+10.7,+19.0]$). The label effect is concentrated on items where the correction flips which operand binds: unlabeled notes fall from 94.7\% to 64.7\% (30 points, 95\% CI $[23.3,37.3]$), while on items whose binding is unchanged both are 99--100\%. Within the former items, order also matters (unlabeled 45.6\% vs 93.3\%); the raw order contrast in unlabeled notes (67\% vs 97\%) mixes these effects (the two halves contain 60\% and 40\% such items). The comparison clause, worth 0 in the first draw, is worth $+9.3$ here ($[+5.7,+13.3]$); what replicates across both draws is its effect on stale reuse, which falls from 42 to 1.

\paragraph{Model size.} At 1.7B, the same three seeds give 67.7\% labeled, 62.7\% unlabeled, 45.0\% selected, and 64.3\% comparison. The rule-over-selected contrast is $+22.7$ points (95\% CI $[+15.7,+29.3]$) and the comparison clause $+19.3$ $[+14.7,+24.3]$; the label contrast is only $+5.0$ $[-1.0,+11.3]$ and varies across seeds ($+10$, $-2$, $+7$). On binding-switch items the label contrast is $+8.0$ $[-0.7,+17.3]$ versus $+2.0$ non-switch, so the 4B switch-localized label effect is not recovered at 1.7B. Comparing the same items, the 4B$-$1.7B difference is $+9.7$ points (95\% CI $[+3.3,+16.0]$) overall and $+22.0$ $[+13.3,+30.7]$ on switch items, so the drop is not just noise. The comparison clause is larger here than at 4B, and on non-switch items the selected and comparison arms are as high as or higher than the rule arm. The label/switch pattern is thus model-size dependent.

\section{Rule Identity: Answer Correctness Is Not Preservation}
\label{sec:identity}

The ablation says what a note must contain, but it scores answers. A memory could answer a particular correction correctly while storing an expression that is not the intended rule---for instance, storing cap x days when the intended rule is min(actual, cap) x days, if the cap happens to bind both before and after the correction. We therefore evaluate \emph{identity}: execute the stored expression on two hidden premises that flip which operand binds, and require both results to match the intended rule's.

\paragraph{Paired design.} We build 400 items in which two rules---min(actual, cap) x days and cap x days---produce the same initial answer but diverge once the cap is raised above the actual price. The trace states the rule; a writer trained to emit rules in a closed grammar transcribes it into a typed ledger; the ledger is frozen before the correction is revealed; a renderer expands it without access to the intended rule; and a 4B reader recomputes under the correction.

\begin{table}[t]
\centering
\small
\begin{tabular}{lrrr}
\toprule
Memory source (400 items each) & rule identity & revision correct & right answer, wrong rule \\
\midrule
Oracle rule & 100 & 91 & 0 \\
Writer, frozen ledger & \textbf{94} & \textbf{86} & \textbf{0} \\
Grammar selector & 65 & \textbf{98} & \textbf{33} \\
\bottomrule
\end{tabular}
\caption{Answer accuracy and rule identity on the same audit. The writer path preserves the rule and pays a small accuracy cost; the selector path answers more often but a third of its correct answers rest on the wrong rule. Oracle (given the ground-truth ledger) and writer rows are the 400-item paired design; the selector row is the 400-item grammar experiment with the same identity audit.}
\label{tab:identity}
\end{table}

Table~\ref{tab:identity} gives the result. The writer path preserves the intended rule on 94\% of items and answers 86\% correctly, against 100\% and 91\% for an oracle memory, which is given the ground-truth ledger; the 5-point accuracy gap is consistent with the 6\% identity loss, and no item receives a right answer from a wrong rule. A grammar-based selector, which enumerates expressions consistent with the observed values and picks one from the trace, answers 98\% but matches the intended rule only 65\%: 33\% of its correct answers come from a wrong rule that happened to agree on the observed data. The two paths use different traces, so we do not claim a cross-experiment ranking; what the selector shows within its own experiment is that high answer accuracy can coexist with low identity. Within its own experiment its accuracy is high because its expressions reproduce the observed value and survive corrections that leave the binding unchanged; the oracle's 91 comes from a different trace, so we read identity, not the gap between the two accuracies. A ten-probe audit that adds equality, extreme ratios and day changes leaves the writer and selector identity unchanged (374/400 and 259/400), so the two-probe audit is not an artifact of its probes. The same audit moves the ambiguous-writer figure from its raw two-probe count of 88/300 to 82/300, matching the conservative 82 of 300 used in Section~\ref{sec:ambiguity}.

The practical consequence is that memory evaluations need an identity audit in addition to end-point accuracy. The audit is cheap---two evaluations of the stored expression---and it changes conclusions: an expression that answers a correction correctly is not evidence that the computation was preserved.

\section{Ambiguity: Represent It, Then Ask}
\label{sec:ambiguity}

Some traces do not determine the rule. When the cap binds, cap x days and min(actual, cap) x days give the same initial answer; a trace that states only the value is consistent with both. A writer given such a trace guesses: it picks a rule on every item, matches the hidden one only 27\% of the time (82 of 300 items, treating the six whose two probes both hold the day fixed as failures); the pick is not a coin flip, since the writer never emits the min form (61\% cap, 18\% price, 14\% self-referential), and answers the correction correctly 36\% (4B) and 48\% (flash) of the time, against 87\% and 100\% with the true rule.

A grammar plus consistency check can detect the ambiguity, because two candidates fit the observed values. Three interventions follow. First, training the writer to emit a \emph{rule set} when the trace is ambiguous and a single rule otherwise separates the two cases perfectly on constructed items (150/150 ambiguous items get the two-member set; 150/150 unambiguous items get the single correct rule). Second, the system answers only when the candidates agree after the correction and abstains otherwise; on ambiguous items it abstains, trading coverage for correctness. Keeping the ambiguity visible rather than collapsing it has the same effect in conflict-bearing memory stores, where it improves abstention and auditable correction \citep{volkov2026statefuse}. Third, one question recovers coverage: a question is chosen only if the candidate rules give different answers to it, the user's answer is mapped through semantic descriptions, and the resolved rule is used for the recomputation---100\% correct on 150 ambiguous items with one question each. Free-form generated questions reach 67\%, a model-selected question from a menu 84\%, and deterministic filtering of the menu 100\%: question selection is a verification problem, not a generation one.

\paragraph{How general is the probe?} The 100\% ambiguity result above is for the constructed $\{\min,\mathrm{cap}\}$ pair. We re-ran the first observation of 200 items from the observation study below; after it the residual set is one of four pairs ($\{\min,\mathrm{cap}\}$, $\{\min,\mathrm{actual}\}$, $\{\mathrm{actual},\max\}$, $\{\mathrm{cap},\max\}$). A single fixed probe of the kind used above separates 143 of the 200 pairs (50 of 100 when the four pair types are balanced); the candidate-set filter separates all 200. A fixed sequence would need a second question on the remaining 57. The earlier menu figure of 84\% was measured under a short-answer protocol (only the option number, 8 tokens). When the same model is asked to write out each candidate's answer to each menu option before choosing, it selects a separating question on all 150 ambiguous items, and on all 150 when the semantic option is removed; the deterministic filter also reaches 100\%. With a shuffled menu the model reaches 95/100 (two outputs hit the token limit before answering). Question selection is therefore a verification step; the model can perform it when explicitly asked to, and a candidate-set filter performs it without a model.

These results are a controlled demonstration. The ambiguity is constructed, the candidate set is fixed by the grammar, and filtering guarantees a separating question; we do not show that real traces are reliably recognised as ambiguous, and the question must not use the eventual evaluation correction.

\section{Updating and Checking the Ledger}
\label{sec:update}

\paragraph{Updating.} A 4B trained on 3,309 synthetic ledgers rewrites a ledger after single corrections (100\% exact) and on a family it has never seen (95\%), preserving the rule line in every case, where the untuned model reaches 38\% and 34\%. In a true rollout, where each step consumes the model's own previous output, 89 of 90 chains of one to five steps stay exact (untuned: 17 of 90); the one failure is an arithmetic slip in a tax computation.

\paragraph{Checking is not updating.} An update-only reviser is not a checker: it flags a corrupted rule line on only 9\% of items (34\% when the rule is malformed). Training a consistency question as a second task fixes detection---98\% of parseable rule--value conflicts and 100\% of malformed rules---without losing update accuracy (100\% on held-out ledgers). A separate conditional-training run, given the update prompt as input, learns to stop instead of updating: it refuses all 683 constructed corruptions without emitting a ledger, and updates all 346 clean controls without a false refusal. A ledger-only check cannot reject a rule that is internally consistent but wrong---the cap-binding case of Section~\ref{sec:identity} is one---so identifying the intended rule still needs the trace or a separating question.

\section{Design Implication: Six Components}
\label{sec:design}

\begin{figure}[t]
\centering
\includegraphics[width=\linewidth]{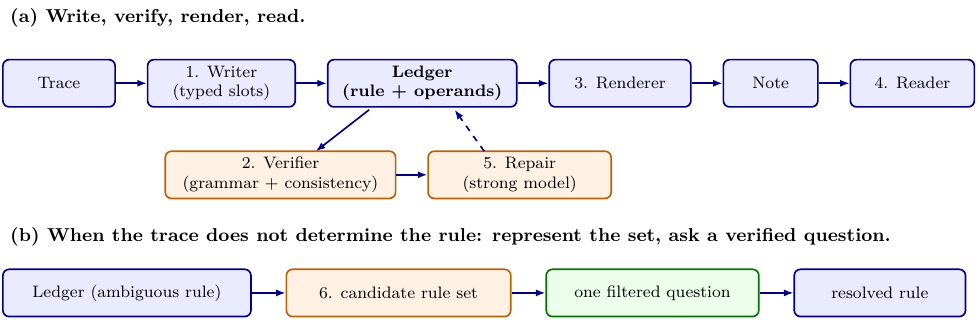}
\caption{Revision-Ready Memory as implied by the measurements. (a) A trace is written into a typed ledger whose rule is checked for consistency; malformed rules are repaired; the ledger is rendered for the reader, which recomputes. (b) When the trace does not determine the rule, the ledger carries a candidate set and one verified question resolves it. The verifier checks internal consistency, not rule identity; identity is measured by the identity audit of Section~\ref{sec:identity}.}
\label{fig:system}
\end{figure}

The measurements imply a memory with six drawn roles: a \emph{writer} that fills a typed ledger (1.7B: 0\% to 99\% complete, 99\% correct values on the travel rule; 4B: 100/100 on a second rule family), a \emph{grammar} that constrains rules to operators and fields (100\% identity on the three rule families it was trained on; the 94\% in Table~\ref{tab:identity} comes from the separate paired audit; 0\% for a held-out operator), a \emph{renderer} that expands the ledger into a reader-usable note (16\% to 98\% for a 4B reader), a \emph{reader} that recomputes, a \emph{verifier and repair} step (68\% of 61 malformed rules repaired by a stronger model, against 0\% by the tuned writer), and an \emph{ambiguity} path that carries a rule set and asks a verified question. Figure~\ref{fig:system} shows the arrangement. We present it as an implication of the four measurements rather than as an independently validated system: the components are measured in different settings, and an end-to-end evaluation of the full loop on unfamiliar traces remains open. A seventh role, updating and checking the ledger after a correction, is measured separately in Section~\ref{sec:update}.

\section{Boundaries and Limitations}

\emph{Identity versus answer.} The audit shows that answer accuracy is not evidence of rule preservation. Within one experiment the selector answers 98\% correctly while matching the rule 65\% of the time, so accuracy alone does not say which rule was kept.

\emph{Coverage.} A writer trained on a closed vocabulary cannot express a held-out operator (0\% identity), so the grammar's vocabulary must cover the operators the traces use. The grammar extends the answerable set before it extends the identifiable set.

\emph{Questions.} Clarification helps only when the question is verified to separate the candidates; model-generated questions are worse than a filtered menu.

\emph{Unfamiliar families.} A writer trained on two arithmetic families and tested zero-shot on a third with new field names folded values into expressions: 35 of 200 items produced any derived line, and none of the 70 derived expressions referenced a premise name. Training on renamed variants of other families, with an instruction to reference names, changed this on the same held-out family: 179 of 200 items produced derived lines, all 358 derived expressions referenced premise names, 90\% matched the intended rule under the identity audit, and downstream accuracy was 96\% against 92\% for an oracle ledger. Under this recipe, name referencing is learnable: end-point accuracy stayed high in both runs---98\% with the folded writer and an oracle ledger, and 96\% (writer) against 92\% (oracle) after name training---so accuracy alone does not reveal whether the structure was learned. A paired test then narrows the result: with two rate fields of equal value and a trace that names only one as the sale-price driver, we execute each frozen ledger directly under both perturbations. The writer passes both identity probes on 68 of 100 pairs and never shows a slot bias (no pair passes only the A half or only the B half); in the other 32 pairs one of the two items fails both probes, from a malformed or wrong-field expression that does not reproduce the recorded value even at the original premise, while the other item passes both. A fixed-template ledger passes 0 of 100 pairs, and an oracle ledger passes all 100. Name referencing transfers, but disambiguating two equally plausible fields still fails a third of the time.

\emph{Natural traces.} In a pilot on 219 GSM8K problems (208 raw, 191 ledger and 207 symbolic records, 188 with all three), we changed one number in the question and asked the same reader to recompute from three memories: the raw solution text, a ledger built mechanically from the solution's equations, and a symbolic rewrite produced by a strong model. With the question visible, flash scored 52\%, 51\%, and 52\% and the 4B reader 6\%, 8\%, and 10\%. With the question hidden---so that the reader must rely on the record---flash scored 40\%, 26\%, and 23\% and the 4B reader 5\%, 6\%, and 6\%. At 4B the differences are a few items either way (visible: 6, 8 and 10\%; hidden: 5, 6 and 6\%), and hiding the question hurts the ledgers more than the prose: bare equations lose the units and referents a reader needs to apply a substitution. We therefore treat the synthetic results as the controlled evidence and this pilot as a boundary.

\emph{Retention.} In a 20-step sequence the reviser is stable: without pruning, exact accuracy stays at 100\% through step 20. Pruning the ledger after the fact breaks it: dropping rule expressions or derived values at step 10 drops post-prune accuracy from 100\% to 0\%, and dropping premises not changed recently to 11\%. Compressibility therefore has to come from what is written, not from post-hoc pruning.

\emph{Observations versus identifiability.} A rule can also be inferred from several (premise, outcome) observations instead of a stated rule. With random observations, the grammar's consistent set shrinks to one candidate in 38\% of items after two observations and 78\% after five; the true rule is always in the set, but a model asked to choose between the two survivors is at chance (49\%), because those observations never separate the candidates. When the observations span the binding regime---one actual price below the cap and one above---two observations identify the rule in 100\% of items. Identifiability is a property of the observations, not of their number.

\emph{Notation.} On the same 400 paired items the 4B reader scores 91\% on the symbolic rule form, 98\% when the same rule is written in words with labeled operands, 0.5\% (2 of 400) when the rule is dropped and only values remain, and 82\% when the raw trace is supplied. What matters is that the rule and its operand roles are stated; among notations that state them, words are worth 7 points over symbols at this reader.

\emph{Scope.} Items are templated and the main results use one 4B reader and one seed; the note ablation is replicated on three 100-item draws at 4B and 1.7B, and the compression curve has a three-seed check on a 100-item subset. The writer, grammar, and ambiguity experiments use synthetic rule families with fixed schemas; repair is measured in a single pass; ambiguity is constructed rather than sampled from agent logs. The largest open question is rule coverage in the wild: recovering an unfamiliar computation, before knowing how it will be revised, from a trace that may not state it.

\section{Conclusion}

A memory that stores conclusions can answer yesterday's question and fail tomorrow's correction. Revision-readiness depends on what is stored---a rule with labeled operands, rendered in a form the reader can use, with ambiguity represented rather than guessed---and it must be measured with identity, not only with answers. Recall alone cannot distinguish memories; revision, and the survival of the intended rule, can.

\appendix
\section{Reproduction}
All generations are greedy. Items, notes, and harness are released at
\url{https://github.com/Dongwu259/revision-ready-memory}. The paired ablation uses deterministic notes rendered from ground truth at matched length. Writers are LoRA adapters (r=8) trained for two epochs on templated items with held-out wordings and an operand-order reversal set. The rule-set writer is trained on 1,600 unambiguous and 850 ambiguous items; the local interpreter runs on Qwen3-4B. Readers are Qwen3-4B and Qwen3-1.7B, greedy; summaries, grammar selection and probing use deepseek-flash with thinking disabled; no hyperparameter search is performed. The paired-dependency scorer is validated before use: two oracle ledgers pass all four trace/probe combinations, while two copies of a fixed-template ledger pass only the A half and earn zero pair credit; scores are grouped by pair ID. The ledger reviser is a 4B LoRA adapter trained for two epochs on the E8 splits (3,309 ledgers, including three-step cascades and no-op corrections); evaluation is by exact match of the rewritten ledger, with rule-line identity checked separately. The rollout experiment rebuilds each step's prompt from the model's own cleaned output; the untuned baseline uses the same harness without the adapter. The wrong-rule experiments (E9--E11) take the E8 test ledgers, replace or corrupt the rule line, and use three training targets: detection (answer CONSISTENT/INCONSISTENT), refusal (emit INCONSISTENT and stop), and update (emit the corrected ledger). The E8 test split shares 137 of its 346 prompts with the training split, because the value space is small; on the 209 non-overlapping prompts update accuracy is 209/209. Of the 683 corrupted inputs used for refusal, 270 also appear as training prompts; the model refuses all 683, including 413 of the 413 that it never saw.

\section{Component Matrices}
Writer by model and rule family (completion / value accuracy): 1.7B base 0/0 and 18/0; 1.7B tuned 99/99 and 100/92; 4B tuned 96/97 and 100/100. Rule identity audit (two hidden probes): grammar selectors 100/3/91 for min/cap/actual; grammar-trained writer 100/100/100; held-out operator 0. Repair: of 300 ledgers, 61 malformed; a stronger model repairs 68\%, the untuned base 18\%, the tuned writer 0\%. Ambiguity: writer guess 36\% (4B) and 48\% (flash); rule-set output exact 100\% on both test sets; one filtered question 100\%.

{\small
\setlength{\bibsep}{1.5pt}
\bibliographystyle{plainnat}
\bibliography{refs}

\begin{thebibliography}{15}
\providecommand{\natexlab}[1]{#1}
\providecommand{\url}[1]{\texttt{#1}}
\expandafter\ifx\csname urlstyle\endcsname\relax
  \providecommand{\doi}[1]{doi: #1}\else
  \providecommand{\doi}{doi: \begingroup \urlstyle{rm}\Url}\fi

\bibitem[Behrouz et~al.(2024)Behrouz, Zhong, and Mirrokni]{behrouz2024titans}
Ali Behrouz, Peilin Zhong, and Vahab Mirrokni.
\newblock Titans: Learning to memorize at test time, 2024.
\newblock arXiv:2501.00663.

\bibitem[Chen et~al.(2026)Chen, Li, Jiang, and Wo]{chen2026catch}
Jinhao Chen, Xinyu Li, Qinyi Jiang, and Tianyu Wo.
\newblock {CATCH}: Counterfactual assessment of trajectory context handling for
  long-horizon agents, 2026.
\newblock arXiv:2612.15367.

\bibitem[Chhikara et~al.(2025)Chhikara, Khant, Aryan, Singh, and
  Yadav]{chhikara2025mem0}
Prateek Chhikara, Dev Khant, Saket Aryan, Taranjeet Singh, and Deshraj Yadav.
\newblock Mem0: Building production-ready {AI} agents with scalable long-term
  memory, 2025.
\newblock arXiv:2504.19413.

\bibitem[Du et~al.(2026)]{du2026interrs}
Xuan Du et~al.
\newblock Thinking-while-speaking: A controlled, interleaved reasoning method
  for real-time speech generation, 2026.
\newblock arXiv:2605.20946.

\bibitem[Packer et~al.(2023)Packer, Wooders, Lin, Fang, Patil, Stoica, and
  Gonzalez]{packer2023memgpt}
Charles Packer, Sarah Wooders, Kevin Lin, Vivian Fang, Shishir~G. Patil, Ion
  Stoica, and Joseph~E. Gonzalez.
\newblock {MemGPT}: Towards {LLMs} as operating systems, 2023.
\newblock arXiv:2310.08560.

\bibitem[Pan and Chen(2026)]{pan2026scivalidity}
Yuexi Pan and Yongchao Chen.
\newblock The right fact, the wrong decision: {SciValidityBench} for scientific
  agent memory, 2026.
\newblock arXiv:2610.34767.

\bibitem[Ren and Zhang(2026)]{ren2026dcm}
Dawei Ren and Yan Zhang.
\newblock When nothing announces the change: Derivation-certificate memory
  under silent environment drift, 2026.
\newblock arXiv:2611.40585.

\bibitem[Su et~al.(2026)Su, Yang, Li, and Geiping]{su2026multistream}
Guinan Su, Yanwu Yang, Xueyan Li, and Jonas Geiping.
\newblock Multi-stream {LLMs}: Unblocking language models with parallel streams
  of thoughts, inputs and outputs, 2026.
\newblock arXiv:2605.12460.

\bibitem[Volkov et~al.(2026)Volkov, Li, and Luo]{volkov2026statefuse}
Sergey Volkov, Yang Li, and Ye~Luo.
\newblock {StateFuse}: Deterministic conflict-preserving memory for multi-agent
  systems, 2026.
\newblock arXiv:2607.05844.

\bibitem[Wang et~al.(2026{\natexlab{a}})Wang, Liu, Zhang, Wu, Duan, Zheng, and
  Cai]{wang2026pacmi}
Yiqi Wang, Jiaqi Liu, Jiaqi Zhang, Zhangkai Wu, Yiqun Duan, Mingkai Zheng, and
  Taotao Cai.
\newblock {PACMI}: Provenance-aware cascading memory invalidation for long-term
  {LLM} agents, 2026{\natexlab{a}}.
\newblock arXiv:2610.05732.

\bibitem[Wang et~al.(2026{\natexlab{b}})Wang, Zhao, Zhang, Duan, Wu, Zheng, and
  Cai]{wang2026stategraph}
Yiqi Wang, Tongyuan Zhao, Jiaqi Zhang, Yiqun Duan, Zhangkai Wu, Mingkai Zheng,
  and Taotao Cai.
\newblock A state change is local, its consequences are not: Dependency-aware
  state revision for long-term agent memory, 2026{\natexlab{b}}.
\newblock arXiv:2611.02912.

\bibitem[Xu et~al.(2026)Xu, Zhang, Dong, Onizuka, and Xiao]{xu2026memshift}
Zichuan Xu, Haochen Zhang, Yuyang Dong, Makoto Onizuka, and Chuan Xiao.
\newblock {MemShift}: Separating detection from repair in {LLM}-derived
  personal memory, 2026.
\newblock arXiv:2611.02338.

\bibitem[Zeng et~al.(2026)]{zeng2026hippocam}
Xiangyi Zeng et~al.
\newblock Use and disuse: Intent-structured experience consolidation for memory
  and learning in {LLM} agents, 2026.
\newblock arXiv:2610.12124.

\bibitem[Zhang et~al.(2026)]{zhang2026cortex}
Jintian Zhang et~al.
\newblock Cortex: Consolidating context into parametric memory, 2026.

\bibitem[Zhong et~al.(2023)Zhong, Guo, Gao, Ye, and Wang]{zhong2023memorybank}
Wanjun Zhong, Lianghong Guo, Qiqi Gao, He~Ye, and Yanlin Wang.
\newblock {MemoryBank}: Enhancing large language models with long-term memory,
  2023.
\newblock arXiv:2305.10250.

\end{thebibliography}
}

\end{document}